# All-amplitude modulation in a joint Fourier-Spatial optical convolutional neural network for multi-task classification

**SHENGZHI QIANG,[1,*] KAIFAN YANG,[1] JUNSHENG XU,[1] ZHIYAN FU,[1] YUANYI LI,[1] QIAOZHI WANG,[1] RAN WANG,[2] WENDONG MAO,[1] ZHONGFENG WANG,[1]**

*[1]School of Integrated Circuits, Sun Yat-sen University, Shenzhen 518107, China*
*[2]School of Intelligence Science and Technology, Nanjing University, Suzhou 215163, China*
*qiangshzh@mail.sysu.edu.cn

**Optical convolutional neural networks (OCNNs) have attracted considerable attention due to their advantages in parallel image feature extraction and optical information processing. However, existing optical convolutional architectures primarily focus on single-task operations, limiting the reuse of optical modulation layers across different classification tasks. Here, we propose a joint Fourier-Spatial optical convolutional neural network (FS-OCNN) for multi-task classification by integrating Fourier-domain convolution. The proposed architecture incorporates three cascaded 4f convolutional layers and two intermediate spatial modulation layers, all of which employ passive amplitude masks. By jointly optimizing four shared modulation masks and a task-specific Fourier-plane mask, the network enables task switching by replacing only the final mask without modifying the shared optical structure. As a demonstration, the proposed FS-OCNN is evaluated on MNIST, Fashion-MNIST, and Kuzushiji-MNIST, further validating the feasibility of multi-task classification using the shared architecture. These results verify a resource-efficient approach to flexible multi-task optical computing.**

Convolutional neural networks (CNNs) have achieved remarkable success in computer vision applications, including image classification, object detection, tracking, and scene understanding [1], by exploiting local receptive fields and spatial weight sharing to extract informative features. Multi-task learning (MTL) further enables related tasks jointly optimized through shared representations [2,3]. Due to the advantages of low latency, low power consumption, large bandwidth of parallel optical signal processing, extensive matrix operations in the training or inference of neural networks can be equivalent to the propagation process of light [4]. In 2018, Lin *et al.* pioneered diffractive deep neural networks ($D^2NNs$) to perform the all-optical classification [5]. In parallel, Fourier optics provides a physical implementation of coherent convolution through spectral modulation in a 4f system; a framework of Fourier-space $D^2NN$ was proposed [6], suitable for image recognition and classification tasks. Although existing Fourier-domain optical neural networks enable highly parallel processing of two-dimensional optical field images, many reported architectures either rely on optoelectronic hybrid neural networks or $D^2NN$ in Fourier space [7-10]. Cascaded ideal 4f convolutional stages are mathematically equivalent to a single shift-invariant convolution. Therefore, the integration of Fourier-domain convolution and diffraction for generalizable feature processing across multiple tasks remains insufficiently explored.

Multi-task optical computing has been investigated using shared diffractive layers [11,12], demonstrating the feasibility of optical parameter sharing and task reconfiguration. These approaches based on optical multiplexing are constrained by the number of available independent channels and potential inter-channel crosstalk, while increasing system complexity and requirements on device fabrication, alignment, and calibration. Nevertheless, the integration of Fourier-domain convolution and diffraction-mediated spatial mixing for shared feature processing across multiple tasks remains insufficiently explored. In particular, introducing spatially varying modulation between successive stages generally enables a more flexible, spatially dependent linear transformation.

Here, we propose and experimentally investigate a joint Fourier-Spatial optical convolutional neural network (FS-OCNN), a coherent optical network comprising three cascaded 4f convolutional layers interleaved with two diffraction-mediated spatial modulation layers. The five all-amplitude film masks each contain $64 \times 64$ passive modulation elements with a 16-μm pixel pitch. Inspired by multi-task CNNs, four masks are jointly optimized and shared across Modified National Institute of Standards and Technology database (MNIST), Fashion-MNIST (F-MNIST), and Kuzushiji-MNIST (KMNIST), while the final Fourier-plane mask is independently optimized for each dataset. This switch enables task adaptation through single-mask replacement without modifying the upstream optical backbone. Numerical simulations and experimental demonstrations using a three-layer 4f platform are conducted to evaluate the feasibility of this architecture for multi-task classification and reduced task-dependent optical reconfiguration. The FS-OCNN achieves simulated classification accuracies of 95.72%, 85.06%, and 83.56% on the test sets of MNIST, F-MNIST, and KMNIST, respectively. Experimental optical measurements further demonstrate the feasibility of multi-task classification using the proposed architecture.

The architecture of the proposed FS-OCNN is illustrated in Fig. 1(a). It consists of three cascaded optical convolutional (OC) layers and two intermediate optical fully connected (FC) layers, multiplexing the first four layers and using amplitude-only modulation, while the final layer is replaced to switch among three classification tasks without modifying the upstream optical configuration. These layers implement two complementary families of coherent linear operators: Fourier-domain convolution in Fig. 1(b) and spatial-domain diffraction in Fig. 1(c).

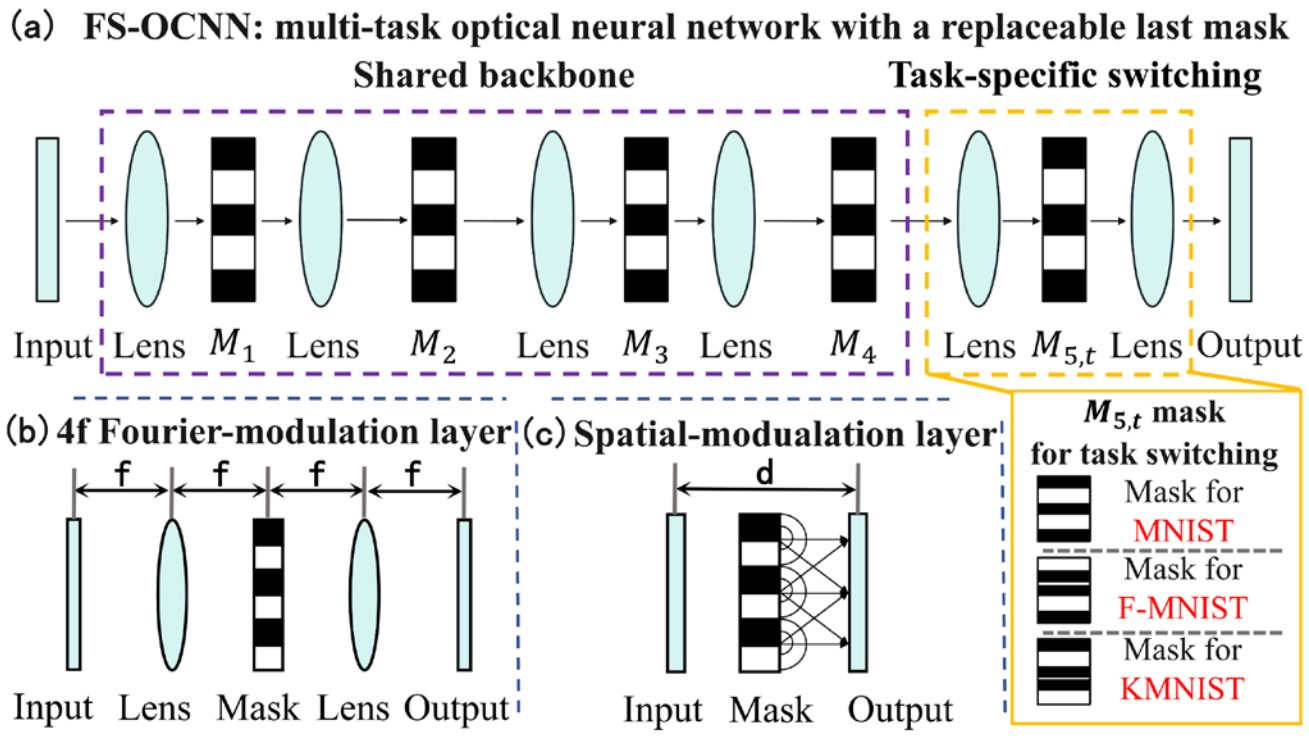

Fig. 1. Architecture of the proposed FS-OCNN for three-task classification. (a)Overall architecture of the five-layers FS-OCNN. (b) Schematic of a 4f Fourier-modulation layer. (c)Schematic of a spatial-modulation layer.

As illustrated in Fig. 1(b), each convolution layer consists of a 4f system, where Fourier ($\mathcal{F}$) and inverse Fourier ($\mathcal{F}^{-1}$)transformations are implemented by Fourier lenses, with a modulation mask positioned at their common Fourier plane. The input image or the optical field from the preceding layer is placed at the input plane of the 4f system, where spatial-frequency filtering enables coherent convolution and feature extraction. The convolution layers provide successive Fourier-domain transformations, while the final Fourier-modulation mask serves as a task-specific adapter for multi-task classification. In Fig. 1(c), the intermediate optical FC layers implement spatial feature mixing through position-dependent modulation and free-space diffraction. Each modulation mask is positioned midway between the output plane of the preceding 4f system and the input plane of the subsequent one; amplitude-only modulation imposes spatially varying transmission, providing a simpler mechanism for selective optical-field modulation. The combined effects of amplitude modulation and diffraction introduce spatially varying optical coupling, enabling feature redistribution and integration across the transverse plane. By alternating Fourier-domain convolution with diffraction-mediated spatial mixing, the proposed architecture realizes a structured coherent optical transformation that supports shared feature processing and task-specific adaptation within a unified optical pathway. In Fig. 2(b), CMOS-based optical classification readout, where ten predefined detector regions, are arranged in a 3-4-3 configuration. The classification result is obtained by comparing the total light intensity in each region. The optical processing layers operate entirely through linear coherent propagation and passive amplitude modulation, without intermediate nonlinear activation or optical-to-electrical conversion. Electronic processing is confined to the final CMOS-based intensity readout and class decision.

The five modulation masks, $M_1, M_2, M_3, M_4$ and $M_{5,t}$, are arranged in the order $C_1 - S_1 - C_2 - S_2 - C_{3,t}$, where $C_l$ denotes a Fourier-modulation layer and $S_k$ denotes a spatial-modulation layer. $C_{3,t}$ specifies the dataset-dependent configuration of the final convolution layers, where $t \in \{\mathrm{MNIST}, \mathrm{F-MNIST}, \mathrm{KMNIST}\}$. All layers are connected by direct optical propagation, without intermediate optical-to-electrical conversion. Meanwhile, the complex amplitude of the incident optical field can be expressed as $U_0 = A_0 e^{j\theta_0}$, where $A_0$ and $\theta_0$ denote the amplitude and phase distributions of the incident optical field, respectively. Under the paraxial approximation, the idealized coherent-field transformation of the $l$-th OC layers from the Fresnel-Kirchhoff formulation is expressed as:

$$U_{out} = \mathcal{F}^{-1}\{\mathcal{F}\{U_{in}\} \cdot M_{2l-1}\} = C_l U_{in}. \tag{1}$$

$M_{2l-1}$ is the free-space amplitude function, when $l = 1,2,3$. With $k = 1,2$, the corresponding FC operator is $U_{out} = S_k U_{in}$. The modulated output obtained on the multi-task classification at the receiving plane is expressed as $U_{out,t} = C_{3,t} S_2 C_2 S_1 C_1 U_{in}$ for $t$-th task. The classification result, $I_t = \iint |U_{out,t}|^2$ is obtained by comparing the total light intensity in each region. The optical processing layers operate entirely through linear coherent propagation and passive amplitude modulation, without intermediate nonlinear activation or optical-to-electrical conversion. Electronic processing is confined to the final CMOS-based intensity readout and class decision. Obtaining the experimental classification probability through SoftMax function, the total loss function considering all tasks is defined as a Cross-Entropy loss:

$$L = \sum_t \alpha_t L_t. \tag{2}$$

In this work, we set $\alpha_t = 1/3$ for $L_{MNIST}$, $L_{F-MNIST}$ and $L_{KMNIST}$, ensuring a balanced performance of different tasks. After the training, the FS-OCNN framework is fixed and amplitude modulation coefficients are determined, which can be used for physical fabrication. we have provided detailed explanations in Supplement 1 (see Section S1).

Modeled using the angular spectrum method, samples from the three datasets contribute to the training of the shared optical masks, while each task-specific Fourier-modulation mask is updated using samples from its corresponding dataset during joint optimization in Fig. 2(b). To facilitate the practical fabrication of amplitude modulation layers with static photographic-film masks, the distance between successive layers was optimized and setting a focal length of Fourier lenses with to be 40 mm that offers the network a highly compact structure. The spatial mask in each gap was centered between the OC layers, with an axial separation of d = 50 mm between those planes. Each of these photographic-film masks contains a 64×64 array of modulation elements with a pixel pitch of 16 μm. The network was trained using 54000 images and 6000 validation images that had been quantized into binary value and the trained model was tested by the official test datasets which consist of 10000 images (see Section S2 of Supplement 1 for details).

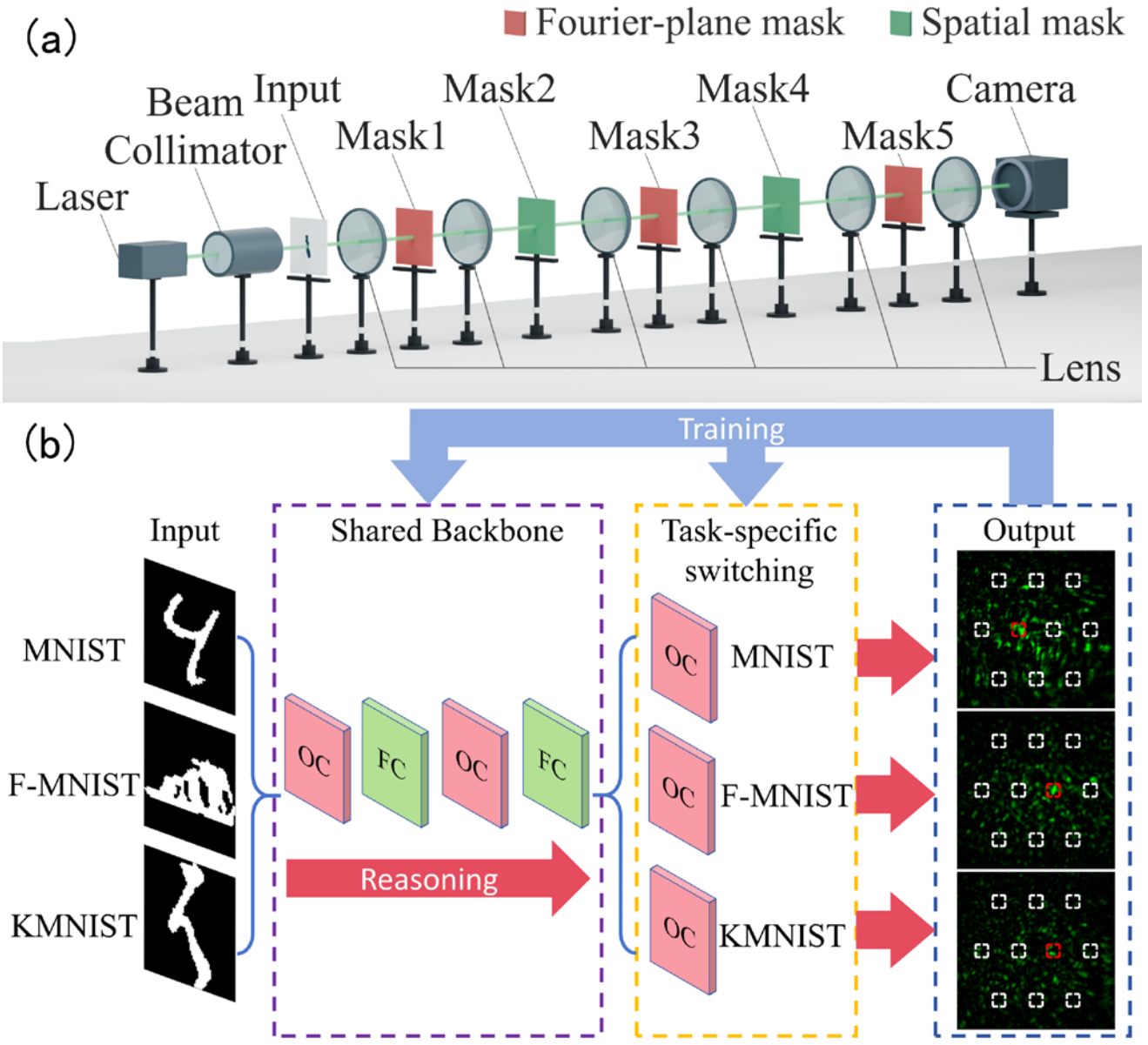

Fig. 2. (a)Schematic diagram of the FS-OCNN experimental structure. (b)FS-OCNN output demonstration on different tasks.

Following the training parameters, three 4f optical systems and five modulation masks are constructed to validate the proposed FS-OCNN illustrated in Fig. 2(a). A 532-nm laser is employed and collimated using a beam collimator. The output intensity distribution is recorded using a CMOS camera (IRAYPLE A3A20CG8, resolution 4000×3000, 1.85 μm pixel size). Classification scores are obtained by integrating the measured intensity within predefined class-detector regions, and the predicted class was determined by the region with the highest integrated intensity. For different classification tasks, the first four layers remain fixed, while only the final OC layer is replaced in Fig. 2(b).

We evaluate ten digit classes from MNIST, ten clothing classes from F-MNIST and ten cursive Japanese character classes from KMNIST. Binary input images of three datasets and corresponding detection regions for multi tasks are illustrated in Fig. 3 and additional numerical results are shown in Section S3 of Supplement 1. For each input sample, the integrated intensity within each class-detector region is normalized by the total integrated intensity over all ten detector regions, separately for measurements. This normalization eliminates differences in the overall intensity scale while preserving the relative intensity distribution and classification decision. As shown in Table 1, the blind test accuracies for MNIST, F-MNIST and KMNIST were 95.72%, 85.06% and 83.56% in simulation. These results in Fig. 3 demonstrated that the FS-OCNN can effectively perform different machine learning tasks, which is in line with expectations.

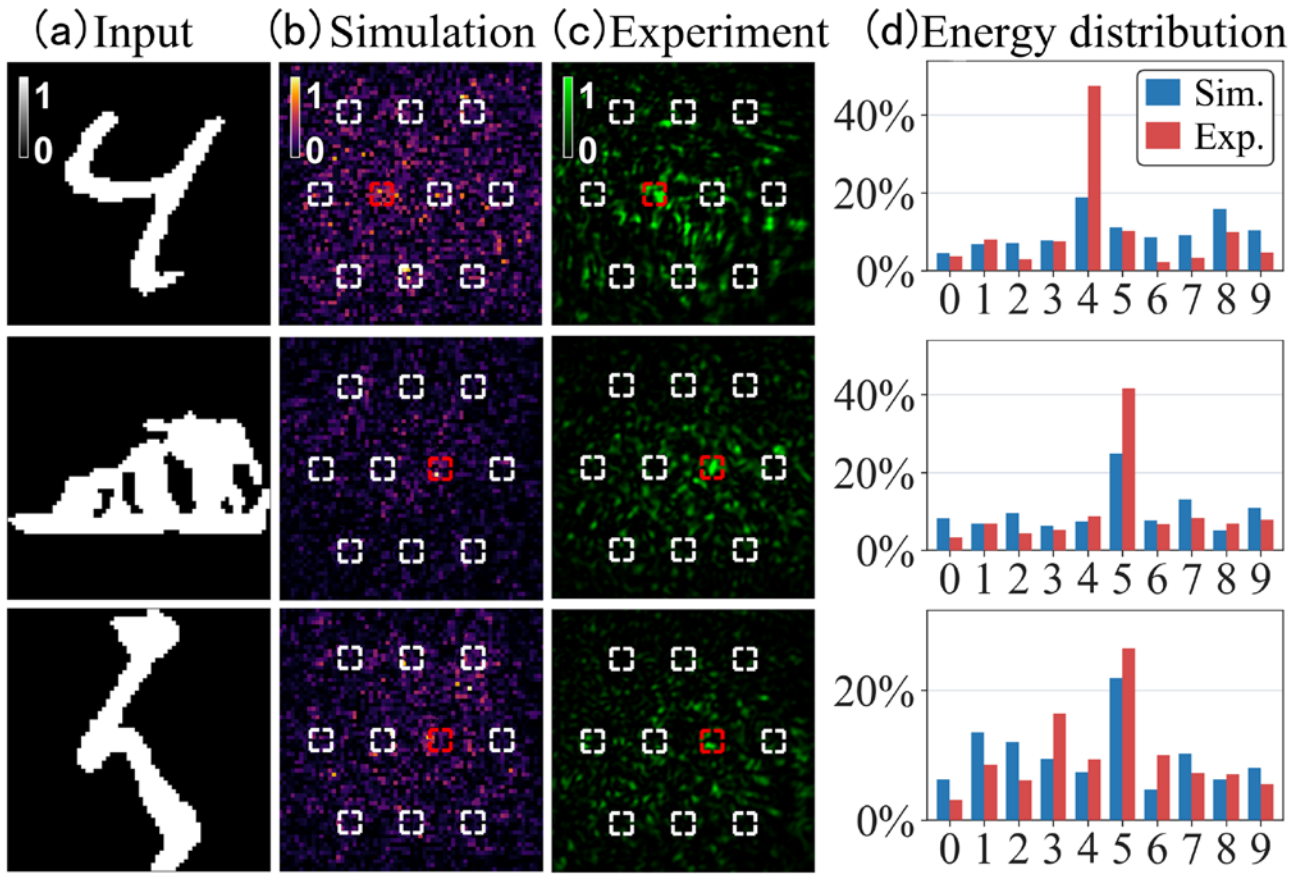

Fig. 3. Numerical and experimental classification results of FS-OCNN for three datasets. (a) Representative binary input images from MNIST, F-MNIST, and KMNIST. (b, c) Corresponding simulated and experimentally measured output intensity distributions. (d) Normalized class-detector intensity scores of the Simulation (Sim.) and Experiment (Exp.).

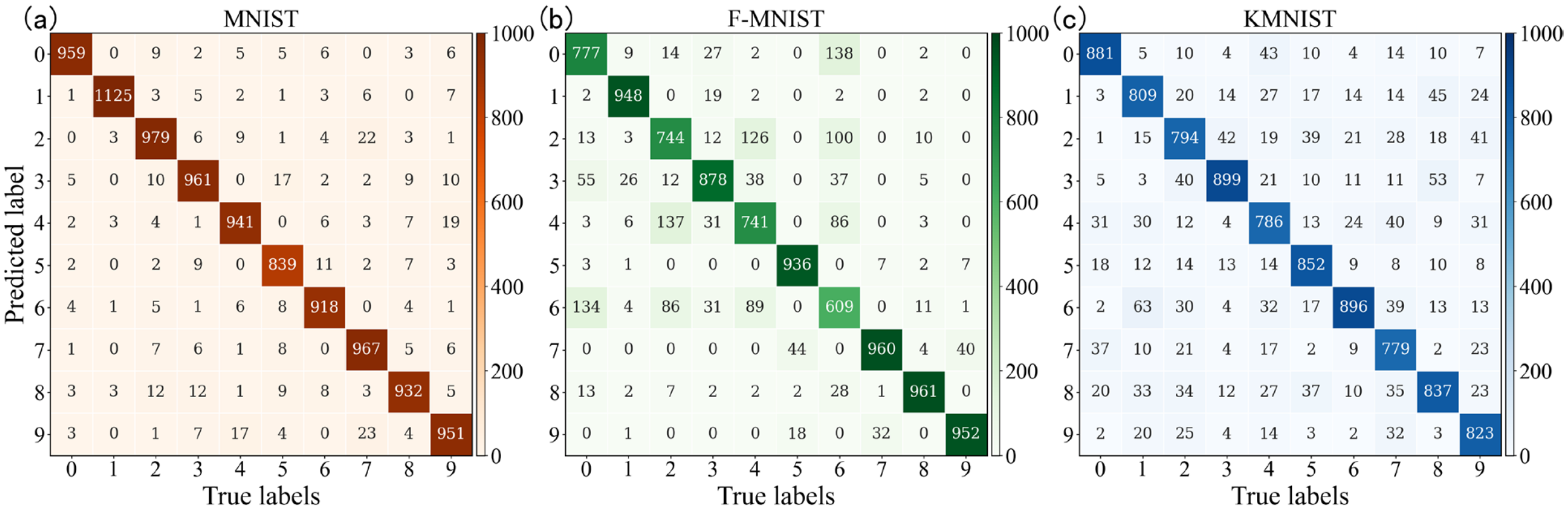

(a) MNIST

| Predicted label \ True labels | 0 | 1 | 2 | 3 | 4 | 5 | 6 | 7 | 8 | 9 |
|---|---|---|---|---|---|---|---|---|---|---|
| 0 | 959 | 0 | 9 | 2 | 5 | 5 | 6 | 0 | 3 | 6 |
| 1 | 1 | 1125 | 3 | 5 | 2 | 1 | 3 | 6 | 0 | 7 |
| 2 | 0 | 3 | 979 | 6 | 9 | 1 | 4 | 22 | 3 | 1 |
| 3 | 5 | 0 | 10 | 961 | 0 | 17 | 2 | 2 | 9 | 10 |
| 4 | 2 | 3 | 4 | 1 | 941 | 0 | 6 | 3 | 7 | 19 |
| 5 | 2 | 0 | 2 | 9 | 0 | 839 | 11 | 2 | 7 | 3 |
| 6 | 4 | 1 | 5 | 1 | 6 | 8 | 918 | 0 | 4 | 1 |
| 7 | 1 | 0 | 7 | 6 | 1 | 8 | 0 | 967 | 5 | 6 |
| 8 | 3 | 3 | 12 | 12 | 1 | 9 | 8 | 3 | 932 | 5 |
| 9 | 3 | 0 | 1 | 7 | 17 | 4 | 0 | 23 | 4 | 951 |

(b) F-MNIST

| True labels | 0 | 1 | 2 | 3 | 4 | 5 | 6 | 7 | 8 | 9 |
|---|---|---|---|---|---|---|---|---|---|---|
| 0 | 777 | 9 | 14 | 27 | 2 | 0 | 138 | 0 | 2 | 0 |
| 1 | 2 | 948 | 0 | 19 | 2 | 0 | 2 | 0 | 2 | 0 |
| 2 | 13 | 3 | 744 | 12 | 126 | 0 | 100 | 0 | 10 | 0 |
| 3 | 55 | 26 | 12 | 878 | 38 | 0 | 37 | 0 | 5 | 0 |
| 4 | 3 | 6 | 137 | 31 | 741 | 0 | 86 | 0 | 3 | 0 |
| 5 | 3 | 1 | 0 | 0 | 0 | 936 | 0 | 7 | 2 | 7 |
| 6 | 134 | 4 | 86 | 31 | 89 | 0 | 609 | 0 | 11 | 1 |
| 7 | 0 | 0 | 0 | 0 | 0 | 44 | 0 | 960 | 4 | 40 |
| 8 | 13 | 2 | 7 | 2 | 2 | 2 | 28 | 1 | 961 | 0 |
| 9 | 0 | 1 | 0 | 0 | 0 | 18 | 0 | 32 | 0 | 952 |

(c) KMNIST

| True labels | 0 | 1 | 2 | 3 | 4 | 5 | 6 | 7 | 8 | 9 |
|---|---|---|---|---|---|---|---|---|---|---|
| 0 | 881 | 5 | 10 | 4 | 43 | 10 | 4 | 14 | 10 | 7 |
| 1 | 3 | 809 | 20 | 14 | 27 | 17 | 14 | 14 | 45 | 24 |
| 2 | 1 | 15 | 794 | 42 | 19 | 39 | 21 | 28 | 18 | 41 |
| 3 | 5 | 3 | 40 | 899 | 21 | 10 | 11 | 11 | 53 | 7 |
| 4 | 31 | 30 | 12 | 4 | 786 | 13 | 24 | 40 | 9 | 31 |
| 5 | 18 | 12 | 14 | 13 | 14 | 852 | 9 | 8 | 10 | 8 |
| 6 | 2 | 63 | 30 | 4 | 32 | 17 | 896 | 39 | 13 | 13 |
| 7 | 37 | 10 | 21 | 4 | 17 | 2 | 9 | 779 | 2 | 23 |
| 8 | 20 | 33 | 34 | 12 | 27 | 37 | 10 | 35 | 837 | 23 |
| 9 | 2 | 20 | 25 | 4 | 14 | 3 | 2 | 32 | 3 | 823 |

Fig. 4. Confusion matrices for (a)MNIST, (b)F-MNIST, and (c)KMNIST.

The corresponding confusion matrices in Fig.4 show that all categories in each task remain distinguishable using the same trained FS-OCNN. Meanwhile, removing FC modulation or shared OC modulation reduces the mean classification accuracy by 7.46 and 1.63 percentage points, respectively, highlighting their complementary contributions to multi-task classification (see Section S4 of Supplement 1). Furthermore, to evaluate the classification performance and parameter efficiency of FS-OCNN, we compared it with representative multi-task $D^2NN$, as summarized in Table 1. Unlike wavelength-multiplexed approaches that require multiple wavelength channels, the proposed FS-OCNN operates at a single wavelength and enables task switching by replacing only the final Fourier-plane mask. Moreover, its binary-amplitude film masks avoid the demanding nanofabrication associated with phase-only metasurface. Compared with the A-DNN and LUMEN-PRO configurations listed in Table 1, which require 160,000 and 200,000 parameters, respectively, FS-OCNN provides a favorable trade-off between classification performance and optical parameter requirements.

**Table 1. The object classification accuracy of three datasets**

| | Accuracy (%) | | | |
|---|---|---|---|---|
| Methods | MNIST | F-MNIST | KMNIST | Learned parameters |
| P-DNN [12] | 91.8 | 90.2 | - | 30,000 |
| LUMEN-PRO [13] | 97.0 | 88.0 | 87.8 | 200,000 |
| A-DNN [14] | 92.7 | 85.4 | 73.9 | 160,000 |
| Proposed | 95.7 | 85.1 | 83.6 | 28,672 |

In this Letter, we proposed an experimentally FS-OCNN, whose architecture combines Fourier-domain filtering for optical feature extraction with spatially varying amplitude modulation for feature redistribution and integration. The alternating Fourier-spatial operators improves classification performance by enabling spatially varying optical transformations. Experimental results demonstrate accurate classification across three image datasets, highlighting the multi-task adaptability of the shared optical architecture. The passive amplitude-only implementation enables coherent optical processing without intermediate optical-to-electrical conversion, while reducing the number of task-dependent physical masks. Additionally, exploring programmable amplitude modulators, such as DMDs or amplitude-only SLMs, to enable electronically controlled task reconfiguration, this architecture could enable electronically controlled task reconfiguration, offering a promising route toward resource-efficient multi-task optical computing for edge intelligence and imaging applications.

**Funding.** The Guangdong Natural Science Foundation (GDNSF2025A1515011630); Nanjing Major Science and Technology Fund (202512134).

**Disclosures.** The authors declare no conflicts of interest.

**Data availability.** Data underlying the results presented in this paper are not publicly available at this time but may be obtained from the authors upon reasonable request.

**Supplemental Document.** See Supplement 1 for supporting content.